# EEG-Based Four-Level Fear Classification: Protocol-Dependent Performance and Variability in Few-Trial Personalization

**Masato Sugata[1] and Ikuko Eguchi Yairi[1]**

[1]Graduate School of Science and Technology, Sophia University, 7-1 Kioi-cho, Chiyoda-ku, Tokyo, 102-8554, Japan

Corresponding author: Masato Sugata (e-mail: m-sugata-4y9@eagle.sophia.ac.jp).

This work was supported by JSPS Grant-in-Aid for Scientific Research (B) JP25K03211 and the Japan Science and Technology Agency (JST) Support for Pioneering Research Initiated by the Next Generation (SPRING) under Grant JPMJSP2169.

**ABSTRACT** Although electroencephalography (EEG)-based emotion recognition can achieve high classification performance, generalization to previously unseen trials and subjects remains challenging. The effectiveness and stability of personalization based on only a few trials also remain insufficiently understood. This study evaluated five deep learning models with distinct architectures using window-wise, trial-wise, and leave-one-subject-out (LOSO) cross-validation (CV) on 144 EEG trials from 28 participants. Fear levels were defined using valence, arousal, and dominance ratings from the Database for Emotion Analysis Using Physiological Signals (DEAP). We also conducted few-trial personalization for 16 target subjects by fine-tuning LOSO models with 1–3 calibration trials, measured calibration gains on matched test sets, and examined factors associated with calibration gain across subjects and calibration/test partitions. Macro-F1 scores ranged from 0.8989 to 0.9971 under window-wise CV but declined sharply to 0.2446–0.3667 across all models under trial-wise CV. LOSO CV also yielded low subject-averaged present-class Macro-F1 scores, ranging from 0.2857 to 0.3502. For few-trial personalization, the 1D-CNN and GIN-LSTM models showed positive mean calibration gains for all three calibration sizes. However, MLP showed negative mean calibration gains relative to its corresponding no-fine-tuning baseline for all three calibration sizes. Calibration gains also varied substantially across target subjects and calibration/test partitions. The examined EEG feature-based distances showed no consistent association with calibration gain. In contrast, calibration gain was associated with calibration-set label composition for some models. These findings underscore the importance of verifying generalization using appropriate evaluation protocols and assessing the effectiveness and stability of few-trial personalization in EEG-based emotion recognition.

## I. INTRODUCTION

Emotion recognition is an active area of research spanning diverse fields, including human-computer interaction (HCI), healthcare, and education. In particular, electroencephalography (EEG), which enables the noninvasive, low-cost measurement of brain activity, has been widely used as a physiological modality for estimating emotional states [1], [2]. Recent research on EEG-based emotion recognition has introduced numerous methods that extend beyond traditional machine learning approaches. These methods employ deep learning architectures, including convolutional neural networks (CNNs), recurrent neural networks (RNNs), and graph neural networks (GNNs), to learn temporal and spatial features associated with emotions [3], [4].

In EEG-based emotion recognition, the graded estimation of fear levels holds considerable promise for social and clinical applications. EEG-based fear recognition is expected to support the assessment of fear and anxiety responses associated with anxiety disorders, obsessive-compulsive disorder (OCD), and post-traumatic stress disorder (PTSD) [5], [6], [7]. It may also facilitate the evaluation of acrophobia and the development of virtual-reality-based exposure therapy [8], [9], [10]. For example, in research on the graded assessment of fear, Bălan et al. [11] defined four fear levels—No, Low, Medium, and High—based on the valence, arousal, and dominance dimensions of the Database for Emotion Analysis Using Physiological Signals (DEAP) [12] and investigated machine-learning-based classification of these levels. Building on this definition, subsequent studies have also examined four-level fear classification using deep learning [13], [14].

However, a major obstacle in four-level fear classification is that high performance achieved with conventional cross-validation (CV) often fails to generalize to unseen subjects. Masuda and Yairi [13] reported 98.79% accuracy with a multi-input CNN-LSTM model combining raw EEG data with peripheral physiological signals, evaluated under 10-fold CV. When data were partitioned by subject and performance on unseen subjects was assessed with leave-one-subject-out (LOSO) CV, accuracy dropped to 27.77%. Similarly, in our previous work [14], several models—including GNNs—achieved over 98% accuracy with 10-fold CV but reached only approximately 37% at best under LOSO CV. These findings indicate that generalizing to unseen subjects remains a critical challenge in four-level fear classification.

When interpreting the substantial performance gap between 10-fold CV and LOSO CV, it is important to consider not only the model's generalization capability but also the possibility of information leakage—the sharing of information between training and test datasets—that may arise from the selected data-splitting method. Previous studies, including binary classification of valence and arousal using the DEAP [12] and DREAMER [15] datasets, as well as epilepsy detection using clinical EEG, have reported that performance may be overestimated when data from the same subject or trial are included in both the training and test sets [16], [17], [18]. In addition, a survey by Liu et al. [19] examined information leakage in EEG-based emotion recognition and emphasized the importance of splitting data at the trial or subject level. In our previous work [14], we compared window-level 10-fold CV with subject-level LOSO CV but did not examine trial-wise CV, which prevents windows of the same trial from being divided between the training and test sets. Therefore, it is necessary to investigate how classification performance varies across different data-splitting units—specifically, at the window, trial, and subject levels—in four-level fear classification.

Furthermore, inter-subject variability and nonstationarity of EEG data limit generalizability across subjects [20], [21]. Because EEG signal characteristics vary not only among individuals but also over time and according to a person's psychological or physiological state, a distribution shift may occur between a source subject and an unseen target subject. Although cross-subject approaches, including distribution alignment and representation learning, have been investigated to address these variations, generalization to unseen subjects remains a significant challenge [20].

One approach to addressing cross-subject distribution shifts involves personalizing a subject-independent model using a limited amount of target-subject data. Previous research has proposed several methods, including combining domain adaptation with fine-tuning [22], employing self-training based on soft pseudo-labels for target-domain adaptation [23], and applying meta-learning to facilitate adaptation from limited samples [24]. These studies demonstrate the potential of target-subject adaptation to improve classification performance on previously unseen subjects.

Crucially, however, an improvement in average performance does not guarantee that few-trial personalization yields consistent gains across target subjects or calibration trial selections. Indeed, prior work has shown that adding a few labeled target trials can provide only limited benefit [18]. Consistent with this finding, our previous study [14] found that although adding random target windows substantially improved accuracy, the gains were modest under strict trial-level partitioning. Because our preliminary study examined only two target subjects, the extent to which few-trial personalization varies across model architectures, subjects, calibration sizes, and data partitions—and the factors associated with these variations—remain insufficiently examined.

To address these challenges, we investigate evaluation-protocol dependence and the effects and variability of few-trial personalization in EEG-based four-level fear classification. Our main contributions are fourfold:

1) Systematic comparison of evaluation protocols: We compare five deep learning models under window-wise, trial-wise, and LOSO CV using the same dataset to assess how classification performance changes with the data-splitting unit.
2) Controlled evaluation of few-trial personalization: We fine-tune LOSO-trained models using 1–3 calibration trials and evaluate their performance on matched test sets within each 3-trial candidate set.
3) Quantification of personalization variability: We assess calibration gains across models and target subjects and quantify variability across subjects and calibration/test partitions.
4) Exploratory analysis of factors associated with calibration gain: We examine associations of calibration gain with label-composition measures and EEG feature-based distances.

## II. MATERIALS AND METHODS

### *A. Dataset and Fear-Level Annotation*

This study used the DEAP dataset [12], which contains EEG and peripheral physiological signals collected from 32

participants who watched 40 one-minute music videos selected to elicit emotional responses. The preprocessed data include 32 EEG channels and eight peripheral channels. However, this study analyzed only the EEG channels (Fp1, AF3, F3, F7, FC5, FC1, C3, T7, CP5, CP1, P3, P7, PO3, O1, Oz, Pz, Fp2, AF4, Fz, F4, F8, FC6, FC2, Cz, C4, T8, CP6, CP2, P4, P8, PO4, and O2).

DEAP assesses emotion in terms of valence, arousal, and dominance, based on Russell’s two-dimensional valence–arousal model [25], with dominance added. Following each video, participants rated these dimensions on a scale of 1–9 using the Self-Assessment Manikin (SAM) [26]. For each participant, the preprocessed data comprise 40 trials × 40 channels × 8,064 samples, covering a 3-s baseline and a 60-s stimulus period, along with four ratings per trial: valence, arousal, dominance, and liking.

Fear-level labels were assigned using the method described by Bălan et al. [11]. As shown in Table I, post-stimulus ratings of valence, arousal, and dominance defined four fear levels based on the association of fear with low valence, high arousal, and low dominance. Ratings on a scale of 1–9 were divided into predefined ranges, and trials outside these ranges were excluded.

Consequently, fear-level labels were assigned to 144 trials from 28 participants (11.25% of the 1,280 trials in DEAP), while the remaining 1,136 trials were excluded. The resulting dataset comprised 7 No Fear, 60 Low Fear, 42 Medium Fear, and 35 High Fear trials, exhibiting substantial class imbalance, particularly in the No Fear class.

TABLE I
DEFINITIONS OF THE FOUR FEAR LEVELS BASED ON VALENCE, AROUSAL, AND DOMINANCE [11]. SQUARE BRACKETS INDICATE INCLUSIVE ENDPOINTS, WHEREAS PARENTHESES INDICATE EXCLUSIVE ENDPOINTS.

| Label | Valence | Arousal | Dominance |
| --- | --- | --- | --- |
| *No Fear* (0) | [7; 9] | [1; 3) | [7; 9] |
| *Low Fear* (1) | [5; 7) | [3; 5) | [5; 7) |
| *Medium Fear* (2) | [3; 5) | [5; 7) | [3; 5) |
| *High Fear* (3) | [1; 3) | [7; 9] | [1; 3) |

## *B. EEG Preprocessing and Segmentation*

The publicly available preprocessed DEAP dataset contains signals downsampled to 128 Hz, band-pass filtered between 4 and 45 Hz, and referenced to the common average. Following our previous study [14], the EEG data for each trial were baseline-corrected using the 3-s period preceding stimulus presentation. This baseline was repeated 20 times to match the 60-s stimulus period and subtracted from the stimulus EEG.

The resulting 60-s signals were segmented into 6-s windows with a 3-s step size, yielding 19 windows per trial. Each window comprised 32 channels × 768 samples (128 Hz × 6 s) and was assigned the same fear-level label as its source trial.

Each window was stored as six consecutive 1-s segments (6 × 32 channels × 128 samples). For non-GNN models, these segments were concatenated temporally to form a 32 × 768-sample window, whereas GNN-based models processed the segments separately as graphs, as described below.

For each cross-validation split, channel-wise means and standard deviations were calculated using only the training data for normalization. These values were then applied without modification to the corresponding validation and test sets.

## *C. Deep Learning Architectures*

To compare evaluation protocols and few-trial personalization, we selected five models with different approaches to representing temporal and spatial features: multilayer perceptron (MLP), one-dimensional convolutional neural network (1D-CNN), long short-term memory (LSTM), Simple GNN, and GIN-LSTM. Both GNN models used the same graph isomorphism network (GIN) encoder [27] but incorporated temporal features differently. All models used the same preprocessed EEG recordings, evaluation partitions, loss function, and training settings. The approximate number of trainable parameters was 6.33 million for the MLP, 0.076 million for the 1D-CNN, 0.083 million for the LSTM, 0.125 million for the Simple GNN, and 2.27 million for the GIN-LSTM. The MLP had more parameters because it directly fed concatenated raw EEG samples into fully connected layers.

### *1) MLP*

The MLP served as a baseline and did not explicitly represent temporal structure or inter-channel relationships. Each raw EEG window (6 s; 32 channels × 768 samples) was flattened into a 24,576-dimensional vector and passed through two fully connected hidden layers containing 256 and 128 units, respectively. Each layer was followed by batch normalization, rectified linear unit (ReLU) activation, and dropout (0.5). The output layer generated logits for the four fear classes.

### *2) 1D-CNN*

The 1D-CNN extracted local temporal EEG patterns from 32 channels × 768 samples using three convolutional layers with 32, 64, and 128 feature maps and kernel sizes of 15, 9, and 5, respectively. Each layer employed batch normalization and ReLU activation, while max pooling (kernel size 4) followed the first two layers. Global average pooling reduced the final features to 128 dimensions, followed by dropout (0.5) and a fully connected classifier for the four classes.

### *3) LSTM*

The LSTM modeled time-dependent relationships in the raw EEG data. Each 6-s window (32 × 768) was transposed into 768 time steps, each represented by a 32-dimensional channel-amplitude vector. A single-layer, unidirectional LSTM (hidden size 128) processed the sequence. The output at the final time step served as the window representation, followed by dropout (0.5) and a fully connected layer that generated logits for the four classes.

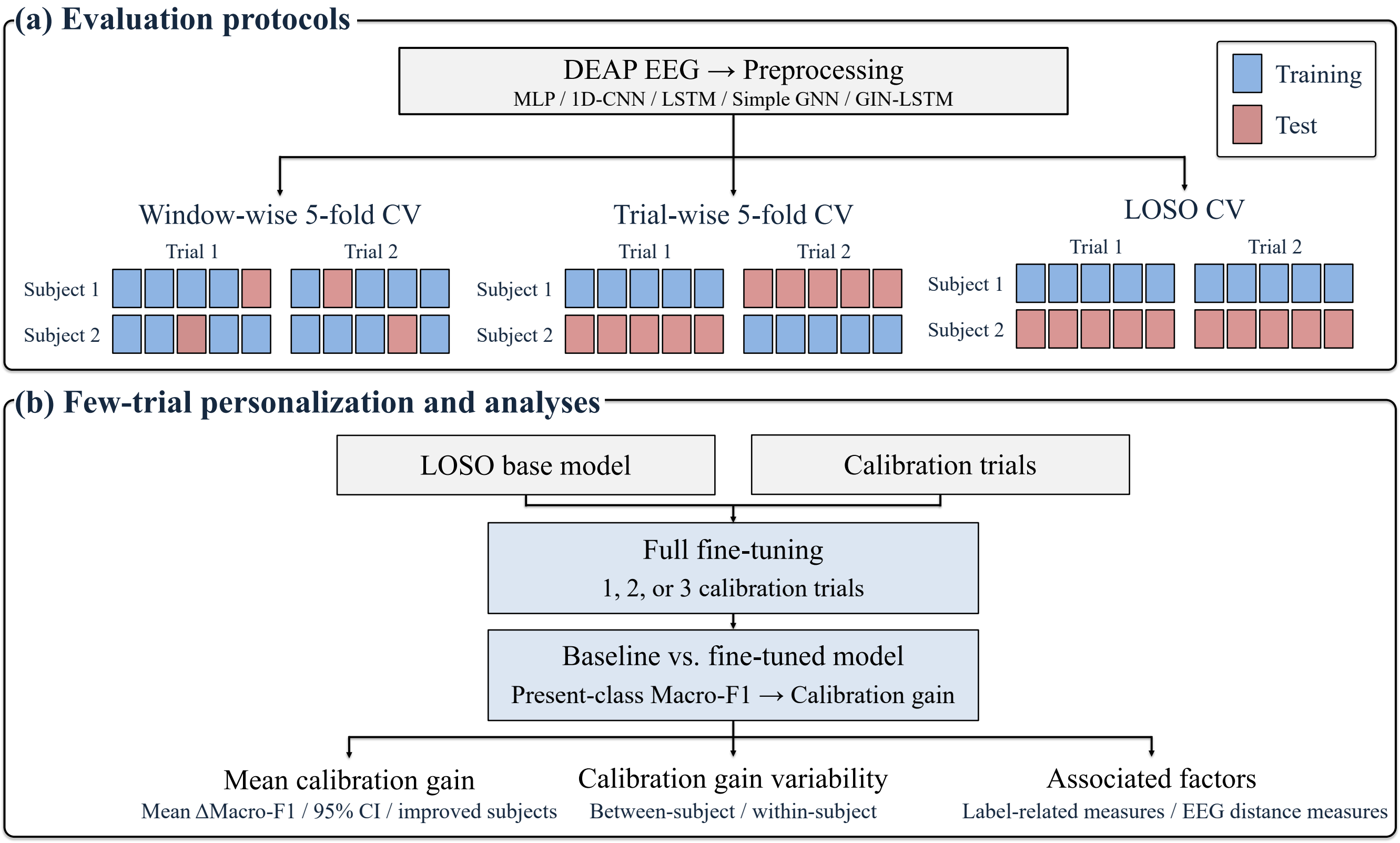

**FIGURE 1. Overview of the evaluation and personalization procedures. (a) Schematic comparison of window-wise 5-fold CV, trial-wise 5-fold CV, and LOSO CV. In window-wise CV, windows from the same trial may appear in both training and test sets. Trial-wise CV keeps all windows from each trial in the same fold, whereas LOSO CV holds out all trials from one subject. (b) Overview of few-trial personalization using LOSO-trained models and subsequent analyses of mean calibration gain, performance variability, and associated factors.**

### *4) Simple GNN*

The Simple GNN represented signal similarities between EEG channels as a graph. Each 6-s window was divided into six 1-s segments, with the 32 channels represented as graph nodes. Each node’s feature vector comprised 128 raw EEG samples from that channel for the corresponding segment.

For each segment, Euclidean distances between node feature vectors were calculated. A k-nearest-neighbor graph ($k = 5$) connected each node to its five nearest neighbors, excluding itself. Bidirectional edges were added if either node selected the other as a neighbor.

A three-layer GIN [27], with 128 hidden features per layer, extracted graph features. Each layer incorporated a two-layer MLP, batch normalization, ReLU activation, and a trainable GINConv $\varepsilon$ parameter. The final $32 \times 128$ node outputs for each segment were concatenated to form a 4,096-dimensional vector. The six segment vectors were averaged over time and then processed using batch normalization, ReLU activation, dropout (0.5), and a fully connected four-class classifier.

### *5) GIN-LSTM*

GIN-LSTM used the same graph construction and three-layer GIN encoder [27] as Simple GNN to model inter-channel relationships within each 1-s segment. An LSTM modeled temporal changes across the six segments.

For each segment, the final $32 \times 128$ GIN outputs were concatenated to form a 4,096-dimensional vector. The six vectors, ordered chronologically, formed an input sequence for the LSTM (sequence length: 6; hidden size: 128). The LSTM outputs were processed using batch normalization and ReLU activation. The six 128-dimensional outputs were then concatenated to form a 768-dimensional representation and passed to a fully connected four-class classifier. This model was based on the GIN-LSTM architecture used in our previous study [14].

## *D. Evaluation Protocols*

To assess how evaluation units affect classification performance, we used three evaluation protocols: window-wise 5-fold CV, trial-wise 5-fold CV, and LOSO CV. The data-splitting procedures for these protocols are illustrated in Fig. 1(a), while Fig. 1(b) summarizes the subsequent personalization and analysis procedures.

For window-wise CV, stratified 5-fold splitting was applied to all 6-s windows by fear-level label. The 19 windows from a trial could fall into different folds, allowing windows from the same trial to appear in both the training and test sets.

For trial-wise CV, stratified 5-fold splitting treated each trial as a unit, ensuring that all 19 of its windows remained within the same fold. Accordingly, windows from test trials were excluded from the training set, although trials from the same participant could be represented in both sets. This protocol assessed generalization to unseen trials rather than to unseen subjects.

For LOSO CV, in each iteration, the model was trained and validated on data from the remaining 27 participants and tested on all trials from the held-out participant. The target subject’s EEG was excluded from training, and performance was evaluated on an unseen subject.

Window-wise CV stratified windows within the training folds into training and validation subsets, using approximately 20% for validation. Trial-wise and LOSO CV split training data by trial, selecting approximately 20% of each fear class’s training trials for validation to avoid placing windows from one trial in both subsets. If a class had one trial, it remained in training; with two to four trials, one was assigned to validation; and with five or more trials, approximately 20% were assigned to validation.

## *E. Model Training Procedure*

All models used cross-entropy loss and the Adam optimizer [28], with a batch size of 64, a learning rate of $1 \times 10^{-3}$, and weight decay of $1 \times 10^{-4}$. No class weighting or oversampling was applied. Training ran for up to 200 epochs under the same settings across all three evaluation protocols.

A portion of each training split was reserved for validation. Early stopping was based on present-class Macro-F1 on the validation set, and training was terminated after 20 consecutive epochs without improvement. The model weights from the epoch with the highest validation present-class Macro-F1 were selected for evaluation. Validation data were used only to select the epoch, not to optimize hyperparameters. Because the study did not aim to compare each architecture’s maximum performance, we fixed each model’s principal hyperparameters before final analysis and kept them constant across protocols.

## *F. Evaluation Metrics*

Because the dataset was highly imbalanced, window-level Macro-F1 was selected as the primary evaluation metric. It assigns equal weight to each class, making it less sensitive to class-frequency imbalance than accuracy. Because some classes were absent from individual test sets in LOSO CV and few-trial personalization, we used present-class Macro-F1, calculated by averaging F1-scores only across classes represented in the ground-truth labels of each test split:

$$\text{Macro-F1}_{\text{present}}^{(s)} = \frac{1}{|\mathcal{C}_s|} \sum_{c \in \mathcal{C}_s} \frac{2TP_{s,c}}{2TP_{s,c} + FP_{s,c} + FN_{s,c}} \quad (1)$$

Here, $Cs$ denotes the set of classes present in the ground-truth labels of test split $s$, and $TP_{s,c}$, $FP_{s,c}$, and $FN_{s,c}$ denote the numbers of true positives, false positives, and false negatives for class $c$ in split $s$, respectively.

For window-wise and trial-wise CV, Macro-F1 scores were averaged across the five test folds. For LOSO CV, scores were calculated for each subject and averaged across 28 subjects. Supplementary LOSO metrics included subject-averaged four-class Macro-F1, calculated using all four classes for each subject, and pooled four-class Macro-F1, calculated from the concatenated ground-truth labels and test predictions across all 28 subjects. Because pooled and subject-averaged metrics differ, and the number of classes represented in present-class Macro-F1 varies by subject, comparisons across metrics or protocols should be interpreted with caution. Sample standard deviations were calculated across five folds for window-wise and trial-wise CV and across 28 subjects for LOSO CV.

For few-trial personalization, present-class Macro-F1 was calculated before and after fine-tuning on the same test set. Calibration gain ($\Delta$Macro-F1) was defined as the present-class Macro-F1 score after fine-tuning minus the score before fine-tuning.

## *G. Controlled Few-Trial Personalization Protocol*

Few-trial personalization was performed to examine whether fine-tuning with a small number of labeled target-subject trials could improve the performance of LOSO-trained models. For each target subject, the base model was trained without that subject’s data. The analysis included 16 participants, each with at least five trials spanning at least two fear classes.

For each target subject, one, two, or three complete trials were used to form the calibration set. Full fine-tuning updated all trainable parameters of the base model. Each calibration-size condition was fine-tuned independently from the same LOSO base model, rather than sequentially from a smaller condition.

Fine-tuning used cross-entropy loss and the Adam optimizer with a learning rate of $1 \times 10^{-4}$, weight decay of $1 \times 10^{-4}$, and a batch size of 32. All conditions were trained for 10 epochs without a validation set. The 1-, 2-, and 3-trial calibration sets contained 19, 38, and 57 windows and required 10, 20, and 20 optimizer updates, respectively. Each fine-tuning condition was repeated using three random seeds. Adam was initialized separately for each fine-tuning run, and batch normalization layers were kept in training mode to update their running statistics. The EEG normalization statistics obtained from the source-subject training data during LOSO training were retained.

To compare calibration set sizes using the same test data, we defined 3-trial calibration candidate sets for each target subject, with all remaining trials reserved for testing. For each selected trial order, the first one, two, or all three candidate trials were used for calibration. Unused candidate trials were excluded from the test set. Thus, the test set remained fixed across calibration-size conditions within each candidate set. This partitioning method is illustrated in Fig. 2.

For each subject, we enumerated all 3-trial candidate sets that left at least two test trials spanning at least two fear classes and selected up to 12 sets. Calibration trials were not subject to a fear-class restriction; therefore, single-class sets were permitted. If more than 12 sets met the criteria, 12 were selected at random. To vary the trials used in the 1- and 2-trial conditions, we selected up to two random trial orders for each set. The 3-trial condition used the same trials regardless of order; however, we fine-tuned and evaluated each selected order and averaged the results. Fixed random seeds determined the sets and orders. Because both calibration and test trials varied across candidate sets, each candidate set defined a different calibration/test partition. The test-set fear-class requirement applied only to offline partition construction; ground-truth test labels were not used for model fine-tuning.

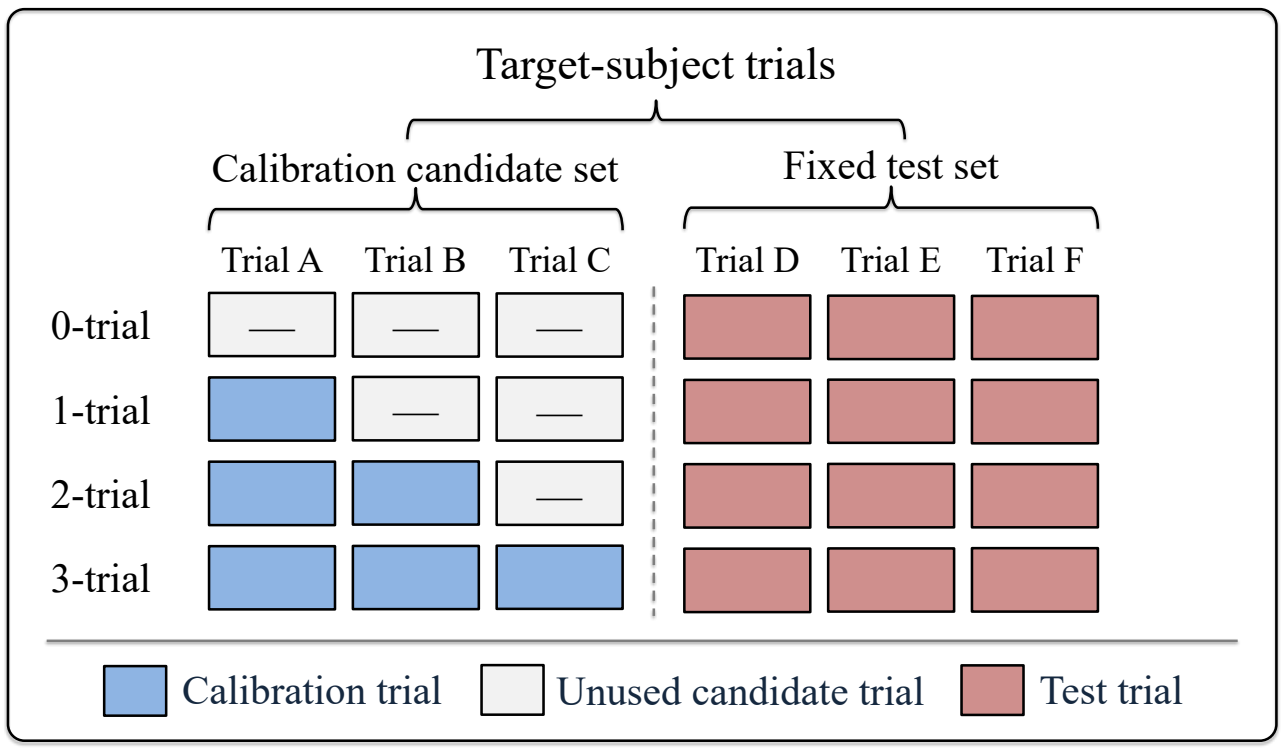

**FIGURE 2. Example of a calibration/test partition for few-trial personalization. Trials A–C form a 3-trial calibration candidate set, while trials D–F form the test set. The 0-trial condition evaluates the LOSO base model without fine-tuning. For the 1-, 2-, and 3-trial conditions, the first one, two, or all three candidate trials are used for fine-tuning, respectively. Unused candidate trials are excluded from testing. Fine-tuning for each condition starts independently from the same LOSO base model, and the test set remains fixed within each candidate set.**

## *H. Calibration Gain and Variability Analysis*

For each personalization condition, calibration gains were averaged across three random seeds and then across trial orders within each 3-trial candidate set. The gains were subsequently averaged across candidate sets for each subject, yielding a mean calibration gain for each target subject.

For each model and calibration size, we calculated the mean calibration gain across 16 subjects and the proportion of subjects with positive mean gains. Uncertainty was estimated using 20,000 subject-level bootstrap resamples, with the 95% confidence interval (CI) defined by the 2.5th and 97.5th percentiles. The primary analysis examined the mean calibration gain, its CI, and the proportion of subjects who improved.

Personalization stability was assessed across calibration/test partitions and subjects. Between-subject variability was defined as the standard deviation of the subject-level mean calibration gains. Within-subject partition variability was defined as the mean, across the 16 subjects, of the standard deviations calculated across each subject’s distinct 3-trial candidate sets. Subjects, rather than candidate sets, were treated as independent units. Calibration gains and related factors were examined through descriptive and exploratory analyses; bootstrap 95% CIs were individual condition-level estimates.

## *I. Factors Associated with Calibration Gain*

To examine factors associated with calibration gain across calibration/test partitions, we calculated three label-composition measures and three EEG distance measures. The label-related measures comprised the number of fear classes in the calibration set, label coverage, and the difference between the label distributions of the calibration and test sets. Label coverage was defined as the proportion of fear classes in the test set that were also present in the calibration set. We quantified the distribution difference as the $L_1$ distance between the four-class relative-frequency vectors of the two sets. We used test-set labels to construct eligible partitions, evaluate classification performance, and calculate label-related factors in this post hoc analysis, but not to fine-tune the model.

The EEG features comprised basic statistics, band power, and channel covariance. Basic statistical features (mean, standard deviation, and root mean square) were calculated for each channel across the 19 windows of each trial and concatenated into a 96-dimensional feature vector. Band power was derived from power spectral density estimates obtained using Welch’s method [29]. It was calculated for each channel across four frequency bands (4–8, 8–13, 13–30, and 30–45 Hz) and then log-transformed. Channel covariance matrices for the 32 EEG channels were calculated for each window, averaged across windows for each trial, and represented by their upper-triangular elements.

EEG features were extracted from the preprocessed, baseline-corrected signals before channel-wise normalization for model training. Each feature dimension was standardized using the mean and standard deviation calculated from the source-subject trials. The three feature groups were analyzed separately. For each group, the Euclidean distance between the mean feature vectors of the calibration and test trials was calculated and divided by the square root of the feature dimensionality.

For 3-trial personalization, Spearman rank correlations between each factor and calibration gain were calculated across calibration/test partitions within each subject and model. Results across trial orders and random seeds for the same candidate set were averaged, with each set treated as one observation. Within-subject correlations were aggregated by model using the median across subjects. Analyses included only subjects with at least four eligible partitions and variation in both the factor and calibration gain; all others were excluded from the corresponding analysis.

TABLE II
CLASSIFICATION PERFORMANCE OF EACH MODEL UNDER WINDOW-WISE 5-FOLD CV, TRIAL-WISE 5-FOLD CV, AND LOSO CV. VALUES ARE PRESENTED AS MEAN (STANDARD DEVIATION) ACROSS THE FIVE FOLDS FOR WINDOW-WISE AND TRIAL-WISE CV AND ACROSS THE 28 SUBJECTS FOR SUBJECT-AVERAGED PRESENT-CLASS AND FOUR-CLASS MACRO-F1 UNDER LOSO CV. POOLED FOUR-CLASS MACRO-F1 WAS CALCULATED FROM THE CONCATENATED GROUND-TRUTH LABELS AND TEST PREDICTIONS ACROSS ALL 28 SUBJECTS; NO STANDARD DEVIATION IS REPORTED FOR THIS METRIC.

| Model | Window-wise CV | Trial-wise CV | LOSO CV | | |
| --- | --- | --- | --- | --- | --- |
| | | | Present-class | Four-class | Pooled Four-class |
| MLP | 0.9971 (± 0.0016) | 0.2446 (± 0.0497) | 0.3502 (± 0.2816) | 0.1669 (± 0.1075) | 0.2326 |
| 1D-CNN | 0.9931 (± 0.0059) | 0.3667 (± 0.0672) | 0.2857 (± 0.2924) | 0.1277 (± 0.0957) | 0.2208 |
| LSTM | 0.8989 (± 0.0256) | 0.3511 (± 0.0627) | 0.3265 (± 0.2516) | 0.1560 (± 0.0978) | 0.2050 |
| Simple GNN | 0.9740 (± 0.0077) | 0.2639 (± 0.0261) | 0.2984 (± 0.2289) | 0.1470 (± 0.0806) | 0.2310 |
| GIN-LSTM | 0.9831 (± 0.0112) | 0.3623 (± 0.0823) | 0.2988 (± 0.2357) | 0.1394 (± 0.0924) | 0.2461 |

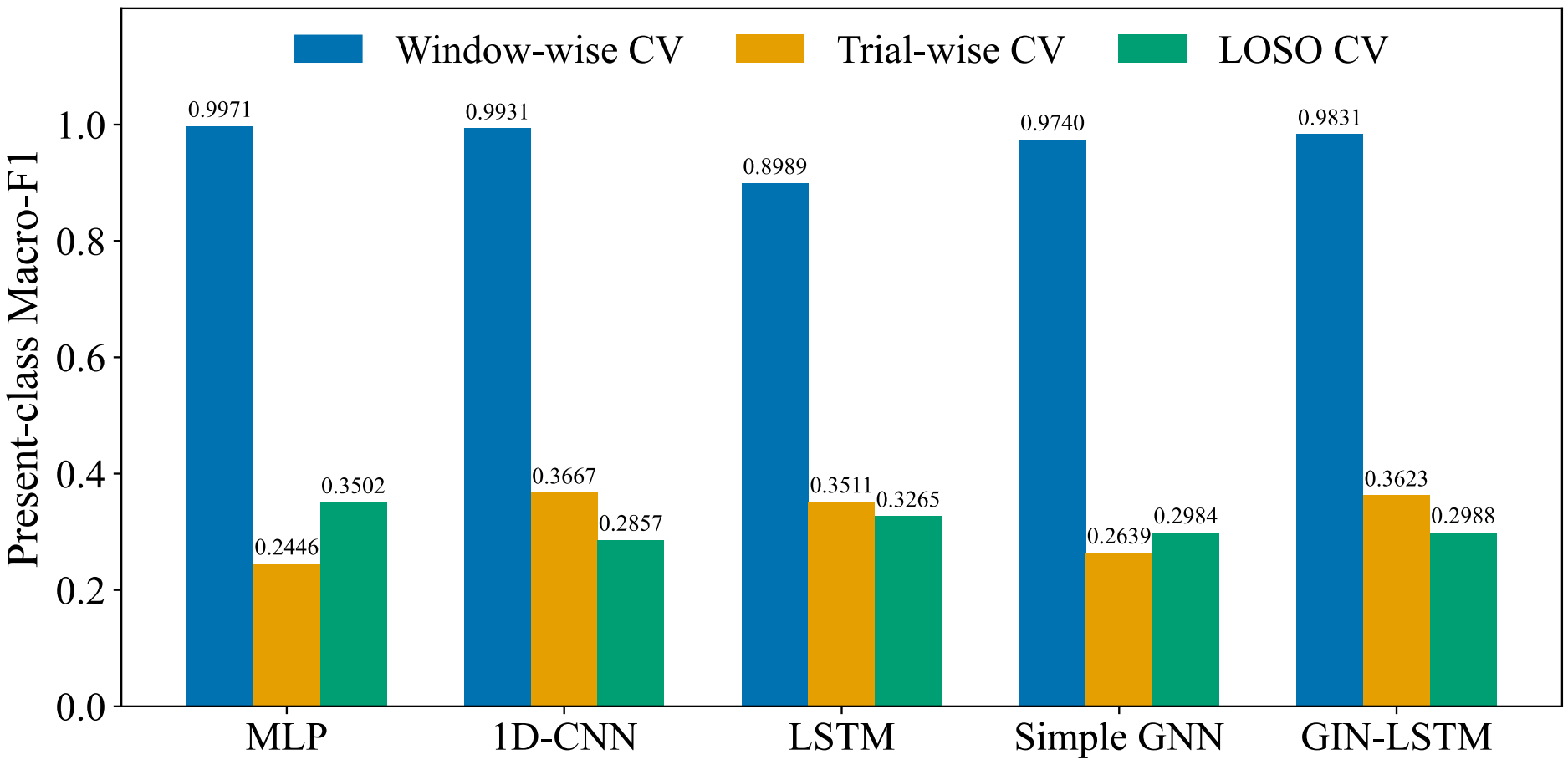

**FIGURE 3. Comparison of the present-class Macro-F1 across the three evaluation protocols (window-wise CV, trial-wise CV, and LOSO CV) for the five models.**

## III. RESULTS

### *A. Performance Across Evaluation Protocols*

Table II and Fig. 3 summarize the classification performance of the five models under window-wise 5-fold CV, trial-wise 5-fold CV, and LOSO CV. Present-class Macro-F1 was highest under window-wise CV for every model: 0.9971 (MLP), 0.9931 (1D-CNN), 0.8989 (LSTM), 0.9740 (Simple GNN), and 0.9831 (GIN-LSTM). Scores decreased to 0.2446–0.3667 under trial-wise CV, with 1D-CNN achieving the highest score (0.3667), followed by GIN-LSTM (0.3623), LSTM (0.3511), Simple GNN (0.2639), and MLP (0.2446). The largest decrease from window-wise to trial-wise CV was observed for MLP (0.7525), followed by Simple GNN (0.7101), 1D-CNN (0.6264), GIN-LSTM (0.6208), and LSTM (0.5478).

Under LOSO CV, the present-class Macro-F1 ranged from 0.2857 to 0.3502. MLP achieved the highest score (0.3502), followed by LSTM (0.3265), GIN-LSTM (0.2988), Simple GNN (0.2984), and 1D-CNN (0.2857). Because the number of fear classes present varied across test subjects, trial-wise and LOSO scores should not be compared directly as measures of generalization performance.

LOSO four-class Macro-F1, calculated using all four classes for each subject, averaged 0.1669 (MLP), 0.1560 (LSTM), 0.1470 (Simple GNN), 0.1394 (GIN-LSTM), and 0.1277 (1D-CNN), all below the corresponding present-class scores. Pooled four-class scores ranged from 0.2050 to 0.2461, with GIN-LSTM achieving the highest score. Thus, MLP ranked highest in subject-averaged present-class Macro-F1, whereas GIN-LSTM ranked highest in pooled four-class Macro-F1. The model rankings therefore differed between these metrics and aggregation methods.

TABLE III
PRESENT-CLASS MACRO-F1 BEFORE AND AFTER FEW-TRIAL PERSONALIZATION, MEAN CALIBRATION GAIN (ΔMACRO-F1), BOOTSTRAP 95% CONFIDENCE INTERVALS (95% CIS), AND THE PROPORTION OF SUBJECTS SHOWING PERFORMANCE IMPROVEMENT AMONG THE 16 TARGET SUBJECTS. WITHIN EACH 3-TRIAL CANDIDATE SET, THE SAME TEST SET WAS USED BEFORE AND AFTER FINE-TUNING AND ACROSS THE 1-, 2-, AND 3-TRIAL CONDITIONS. TRIALS = 0 DENOTES THE PERFORMANCE OF THE LOSO BASE MODEL ON THE CORRESPONDING TEST SET. CALIBRATION GAINS WERE CALCULATED USING UNROUNDED VALUES.

| Model | Trials | Macro-F1 | ΔMacro-F1 | [95% CI] | Improved Subjects |
|---|---|---|---|---|---|
| MLP | 0 | 0.2905 | — | — | — |
| | 1 | 0.2721 | −0.0184 | [−0.0506, 0.0220] | 4/16 |
| | 2 | 0.2589 | −0.0316 | [−0.0659, 0.0010] | 5/16 |
| | 3 | 0.2576 | −0.0329 | [−0.0697, 0.0026] | 4/16 |
| 1D-CNN | 0 | 0.2226 | — | — | — |
| | 1 | 0.2552 | +0.0326 | [−0.0191, 0.0830] | 10/16 |
| | 2 | 0.2735 | +0.0509 | [−0.0188, 0.1295] | 11/16 |
| | 3 | 0.3011 | +0.0785 | [−0.0001, 0.1757] | 11/16 |
| LSTM | 0 | 0.2926 | — | — | — |
| | 1 | 0.2783 | −0.0144 | [−0.0430, 0.0111] | 5/16 |
| | 2 | 0.2953 | +0.0027 | [−0.0446, 0.0471] | 8/16 |
| | 3 | 0.3067 | +0.0141 | [−0.0340, 0.0593] | 11/16 |
| Simple GNN | 0 | 0.3061 | — | — | — |
| | 1 | 0.2975 | −0.0086 | [−0.0530, 0.0392] | 7/16 |
| | 2 | 0.3071 | +0.0010 | [−0.0443, 0.0473] | 7/16 |
| | 3 | 0.3354 | +0.0293 | [−0.0202, 0.0802] | 9/16 |
| GIN-LSTM | 0 | 0.2337 | — | — | — |
| | 1 | 0.2801 | +0.0463 | [−0.0049, 0.1054] | 9/16 |
| | 2 | 0.2880 | +0.0543 | [0.0014, 0.1140] | 11/16 |
| | 3 | 0.2990 | +0.0652 | [0.0097, 0.1276] | 11/16 |

## *B. Effects of Few-Trial Personalization*

Table III presents present-class Macro-F1 scores before and after fine-tuning using one to three calibration trials, along with the mean calibration gains (ΔMacro-F1) across 16 target subjects. Before personalization (Trials = 0), mean scores ranged from 0.2226 to 0.3061; post-personalization changes varied by model and calibration size. The 1D-CNN and GIN-LSTM models showed positive mean calibration gains for all three calibration sizes, whereas MLP showed negative mean gains under all three conditions. These baseline scores were calculated using the test sets associated with the 3-trial candidate sets for the 16 target subjects and therefore differ in evaluation scope from the LOSO CV results in Table II.

For 1D-CNN, mean gains were +0.0326, +0.0509, and +0.0785 with one, two, and three calibration trials, respectively. With three trials, the mean Macro-F1 increased from 0.2226 to 0.3011. GIN-LSTM achieved mean gains of +0.0463, +0.0543, and +0.0652, with the mean Macro-F1 increasing from 0.2337 to 0.2990 in the 3-trial condition. The bootstrap 95% CIs for GIN-LSTM excluded zero in the 2-trial [0.0014, 0.1140] and 3-trial [0.0097, 0.1276] conditions. Although 1D-CNN achieved the largest mean gain with three trials (+0.0785), its 95% CI [−0.0001, 0.1757] included zero.

For LSTM, mean ΔMacro-F1 values were −0.0144, +0.0027, and +0.0141 after one, two, and three calibration trials, respectively. The corresponding values for Simple GNN were −0.0086, +0.0010, and +0.0293, respectively. Both models showed positive mean gains in the 3-trial condition, although their 95% CIs included zero. In contrast, MLP showed mean gains of −0.0184, −0.0316, and −0.0329, with the mean Macro-F1 decreasing from 0.2905 before personalization to 0.2576 after three trials.

In the 3-trial condition, 11 of 16 subjects (68.8%) showed positive calibration gains for each of the 1D-CNN, GIN-LSTM, and LSTM models; 9 subjects (56.3%) for Simple GNN; and 4 subjects (25.0%) for MLP. Thus, positive mean gains did not extend to every target subject.

### *C. Variability Across Subjects and Calibration/Test Partitions*

Figs. 4 and 5 show the variability in calibration gain across target subjects and calibration/test partitions within subjects under 3-trial personalization. Subject-level mean calibration gains varied across both models and subjects, with positive and negative gains observed. For example, Subject 21 showed mean gains of +0.64 with 1D-CNN and +0.35 with GIN-LSTM, while Subject 6 showed a gain of +0.30 with GIN-LSTM. Negative mean gains included −0.20 for LSTM in Subject 3, −0.22 for MLP in Subject 30, and −0.16 for 1D-CNN in Subject 11. Between-subject standard deviations were highest for 1D-CNN (0.1859), followed by GIN-LSTM (0.1252), Simple GNN (0.1070), LSTM (0.0980), and MLP (0.0768).

Calibration gains also varied across calibration/test partitions within subjects. For each subject, the standard deviation of ΔMacro-F1 across distinct 3-trial candidate sets was calculated, and the resulting values were averaged across subjects. The mean within-subject partition standard deviations were 0.1152 for 1D-CNN, 0.1129 for both LSTM and Simple GNN, 0.1093 for GIN-LSTM, and 0.0941 for MLP. For every model, these values exceeded the absolute value of the corresponding mean calibration gain in the 3-trial condition.

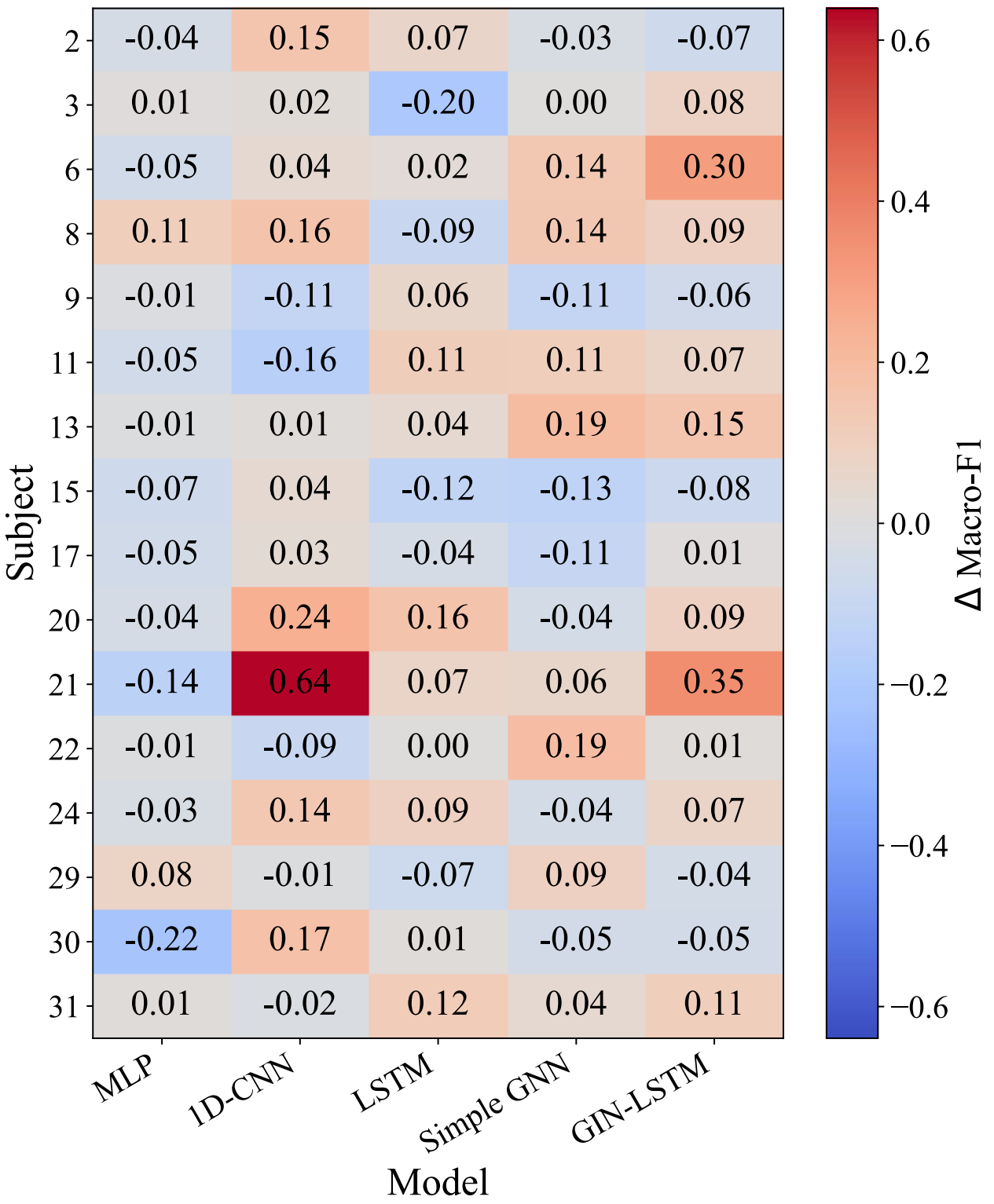

**FIGURE 4. Heatmap of the mean calibration gain (ΔMacro-F1) for each target subject and model under 3-trial personalization.**

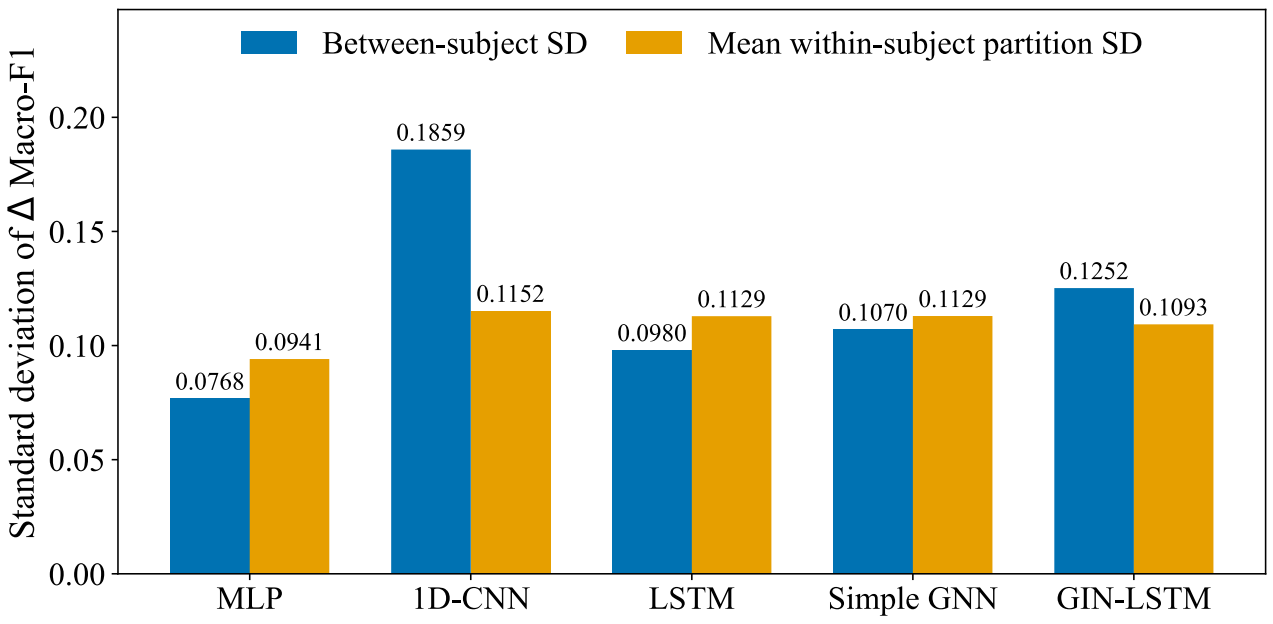

**FIGURE 5. Standard deviations of calibration gain (ΔMacro-F1) across subjects (between-subject) and across calibration/test partitions within subjects (within-subject partition) under 3-trial personalization.**

### *D. Factors Associated with Calibration Gain*

Fig. 6 presents the median within-subject Spearman rank correlations ($\rho$) between the examined factors and calibration gain across calibration/test partitions in the 3-trial condition. For each subject, correlations were calculated across distinct 3-trial candidate sets and summarized using the median across subjects. The absolute values of the median correlations between calibration gain and the three EEG distance measures did not exceed 0.15 for any model. Specifically, median correlations ranged from −0.09 to +0.11 for basic statistical-feature distance, from −0.08 to +0.10 for band-power distance, and from 0.00 to +0.15 for channel-covariance distance.

Larger correlations were observed for some label-related variables. For LSTM, the median $\rho$ was +0.61 for the number of fear classes in the calibration set, +0.47 for label coverage, and −0.23 for label-distribution $L_1$ distance. For GIN-LSTM, the median correlations were +0.39 for both calibration class count and label coverage and −0.39 for label-distribution distance. For MLP, 1D-CNN, and Simple GNN, the absolute values of the median within-subject correlations across subjects were 0.19 or lower for all three label-related measures.

Correlation coefficients were calculated for all 16 target subjects for the three EEG distance measures. Four subjects were excluded from the label-related analyses because the corresponding label measures did not vary across their candidate sets. Consequently, these analyses included 12 subjects.

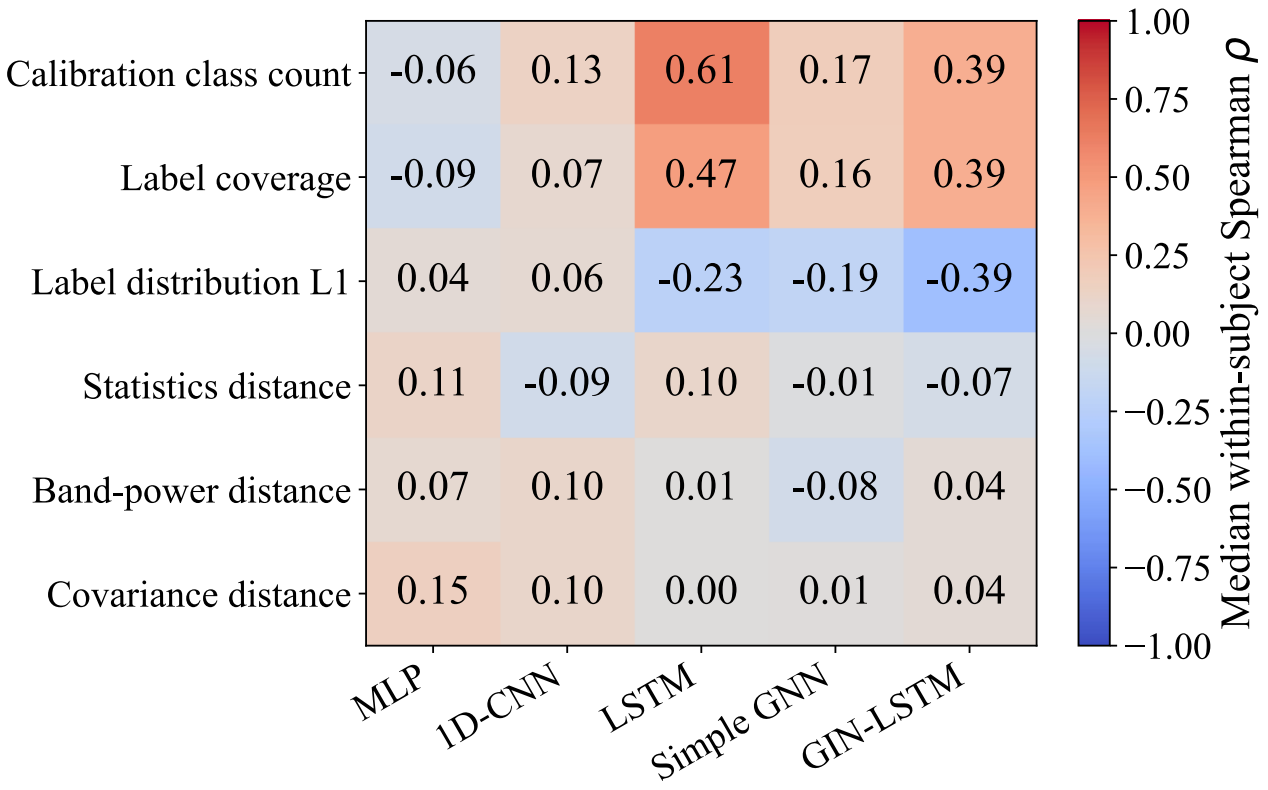

**FIGURE 6. Median within-subject Spearman rank correlation coefficients ($\rho$) between calibration gain ($\Delta$Macro-F1) and the examined factors across calibration/test partitions under 3-trial personalization. Correlations were calculated for 12 eligible subjects for the label-related variables and 16 eligible subjects for the EEG distance measures.**

## IV. DISCUSSION

This study investigates EEG-based four-level fear classification using five deep learning models with distinct architectures to examine how evaluation protocols affect performance, as well as the effectiveness and stability of few-trial personalization. This section addresses issues including information leakage between training and test data arising from evaluation protocols; model dependence in few-trial personalization; variability across subjects and between calibration and test partitions; factors associated with calibration gains; and the study's limitations.

### *A. Impact of Evaluation Protocols and Same-Trial Information Leakage*

The performance of EEG-based four-level fear classification depends substantially on the evaluation unit, with a large performance gap between window-wise and trial-wise CV across all five model architectures. Under window-wise CV, present-class Macro-F1 ranged from 0.8989 to 0.9971, whereas the scores decreased to 0.2446–0.3667 under trial-wise CV, where all windows from the same trial were assigned to the same fold. These protocols assess different generalization conditions. Under window-wise CV, windows from the same trial may be included in both the training and test sets. Given the 6-s windows and 3-s step size used in this study, adjacent windows overlap by 50%. Moreover, windows from the same trial share signal components associated with repeated baseline correction, as well as stimulus content, labels, physiological states, and measurement conditions. In contrast, trial-wise CV ensures that windows from the same trial are kept separate across the training and test sets. This prevents the direct sharing of trial-specific signal patterns and assesses the model's ability to generalize to unseen trials. Thus, the performance decrease of up to 0.75 strongly suggests that same-trial information leakage, arising from temporal proximity and shared signal components, may have contributed substantially to the high classification performance under window-wise CV.

This evaluation-protocol dependence also affected the relative rankings of the models. MLP achieved the highest present-class Macro-F1 under window-wise CV (0.9971) but the lowest under trial-wise CV (0.2446). In contrast, 1D-CNN and GIN-LSTM achieved relatively higher scores under trial-wise CV (0.3667 and 0.3623, respectively). These results indicate that models performing well under window-wise CV do not necessarily generalize better to unseen trials. Previous studies on EEG-based classification tasks have also reported substantial differences in performance depending on the data-splitting method [16], [17], [18]. The present findings extend these observations to four-level fear classification using raw EEG, showing that random window-level splitting may overestimate generalization performance on unseen trials and lead to different conclusions about the relative performance of model architectures. Therefore, evaluation protocols should be selected according to the intended generalization conditions.

Trial-wise and LOSO CV provide complementary insights into generalization to unseen trials and subjects, although differences in evaluation metrics and aggregation methods must be considered when comparing their results. Present-class Macro-F1 ranged from 0.2446 to 0.3667 under trial-wise CV and from 0.2857 to 0.3502 under LOSO CV. However, the trial-wise CV score is averaged across five folds, whereas the LOSO CV score is averaged across 28 subjects with varying numbers of present classes. Furthermore, pooled four-class Macro-F1 under LOSO CV ranged from 0.2050 to 0.2461, yielding different values and model rankings from subject-averaged present-class Macro-F1. These findings indicate that the classes included in the evaluation and the aggregation method can affect relative model performance. Consequently, the additional performance decrease attributable to inter-subject differences cannot be directly quantified from these results. Nevertheless, a substantial performance decrease was already evident when moving from window-wise to trial-wise CV. This suggests that a major bottleneck in this task may lie not only in inter-subject variability, as emphasized in previous cross-subject emotion recognition studies [20], [21], but also in generalization to unseen trials, particularly in learning fear-related features that generalize beyond trial-specific signal patterns.

### *B. Model-Dependent Effects of Few-Trial Personalization*

Although few-trial personalization improved classification performance for certain models, the magnitude and statistical uncertainty of these effects varied substantially across model architectures. Fine-tuning with 1, 2, or 3 calibration trials yielded mean calibration gains of +0.0326, +0.0509, and +0.0785 for 1D-CNN, and +0.0463, +0.0543, and +0.0652 for GIN-LSTM, respectively. Both models showed positive mean improvements for all three calibration sizes. However, the bootstrap 95% confidence intervals excluded zero only for GIN-LSTM in the 2- and 3-trial conditions, whereas the interval for 1D-CNN in the 3-trial condition, which showed the largest mean gain, included zero [−0.0001, 0.1757]. The mean improvements for LSTM and Simple GNN were relatively modest, whereas MLP exhibited negative mean calibration gains across all conditions. These findings suggest that architectural inductive biases may play an important role in determining the effectiveness of few-trial personalization. In particular, the extraction of local temporal patterns by 1D-CNN and the modeling of inter-channel and temporal relationships by GIN-LSTM may have been advantageous when adapting to limited calibration data. Therefore, selecting architectures with appropriate inductive biases may be important for achieving more consistent performance improvements in few-trial personalization.

Regarding personalization with limited target-subject data, some prior studies have reported performance improvements [22], [23], [24], whereas others have found that the gains are limited [18]. Because these studies differ from ours in the target data, the use of target-subject data, and the adaptation techniques employed, caution is warranted when directly comparing the magnitude of performance improvements. In this study, we used a three-step evaluation protocol designed to examine adaptation under limited-calibration conditions: (1) training a LOSO base model that completely excludes the target subject; (2) fine-tuning the model using only 1–3 calibration trials, without requiring all classes to be represented; and (3) evaluating the model on the remaining trials outside the 3-trial candidate set, with the test set held fixed across calibration sizes. The observed differences in adaptation performance suggest that compatibility between model architectures and the available calibration data may be critical to the success of few-trial personalization, particularly when calibration sets contain very few trials without guaranteed class coverage. Differences in model architectures and adaptation conditions may also contribute to the varying results reported in previous studies.

Another notable finding is that a model with relatively strong cross-subject generalization before adaptation may not benefit from personalization when only a small amount of data is available. Specifically, across all 28 subjects, MLP achieved the highest subject-averaged present-class Macro-F1 (0.3502) under LOSO CV. Its baseline Macro-F1 score among the 16 subjects selected for personalization was 0.2905 (Trials = 0). However, fine-tuning resulted in negative mean calibration gains across all three calibration sizes. Compared with other models, the MLP has a large number of trainable parameters (approximately 6.33 million). Full fine-tuning on a very small, imbalanced dataset containing only 1–3 trials may have led to overfitting to the signal patterns in the calibration set. This possible explanation is consistent with the findings of Kumar et al. [30], who reported that full fine-tuning can distort pretrained feature representations and reduce out-of-distribution performance in image classification. In addition, this study updated the running statistics of the batch normalization layers. Consequently, unstable estimates from limited calibration data may have contributed to the performance decline. These results highlight the importance of considering not only pre-adaptation classification performance but also a model's capacity to adapt to small datasets when selecting models for few-trial personalization. They also underscore the need to investigate adaptation strategies better suited to small datasets, such as fine-tuning approaches that restrict parameter updates, to mitigate the risk of overfitting.

### *C. Inter-Subject and Within-Subject Partition Variability*

Performance gains from few-trial personalization varied substantially across subjects, with standard deviations ranging from 0.0768 to 0.1859. Under the 3-trial condition, outcomes differed even with the same model: some subjects improved, others showed little change, and some declined following adaptation. In the 3-trial condition, 11 of the 16 target subjects (68.8%) improved with each of the 1D-CNN, GIN-LSTM, and LSTM models, whereas 9 subjects (56.3%) improved with Simple GNN and 4 subjects (25.0%) with MLP. Thus, even models with positive mean calibration gains did not improve performance for all target subjects. These results highlight the risk of evaluating models solely on mean calibration gain, as this measure may obscure performance declines among individual subjects. It is also essential to examine both the proportion of subjects who improve and the variability across subjects.

Another notable finding is that calibration gain varied not only across subjects but also across calibration/test partitions within the same subject. For the 3-trial condition, we calculated the standard deviation of ΔMacro-F1 scores across partitions for each subject and then averaged these values across all subjects. Depending on the model, the resulting values ranged from 0.0941 to 0.1152. Notably, for every model, these values exceeded the absolute mean calibration gain under the same conditions, which reached a maximum of 0.0785. Thus, the observed variability across calibration/test partitions was substantial relative to the average improvement from personalization. However, because different 3-trial candidate sets alter both the calibration set and its corresponding test set, the observed variation cannot be attributed solely to the choice of calibration trials. Nevertheless, evaluations based on a single calibration/test split risk producing a perception of personalization effectiveness that depends on the selected split. Repeated evaluations across multiple partitions are therefore necessary.

One potential explanation for the substantial variation across these partitions is trial-to-trial variability within the same subject. Previous studies have reported that neural activity can vary across trials, even when the same stimulus is presented repeatedly [31], and that the extent of this variability in EEG signals differs among individuals [32]. Furthermore, because DEAP presents different video stimuli across trials, differences in stimulus content and elicited emotional responses may also contribute to trial-to-trial variability in EEG patterns. A calibration set containing only 1–3 trials may not adequately represent the EEG patterns or fear classes present in the target subject’s remaining trials. This lack of representativeness may have substantially influenced performance following fine-tuning. The substantial inter-partition variability observed in this study highlights the importance of ensuring calibration data quality, including class composition and signal representativeness, in addition to quantity, as measured by the number of trials.

## *D. Factors Associated with Calibration Gain in Few-Trial Personalization*

To investigate factors associated with variation in calibration gain, we examined EEG feature-based distances and calibration-set label composition. The examined EEG feature-based distances showed no consistent pattern of association with calibration gain across subjects. For each of the 16 target subjects in the 3-trial condition, we calculated within-subject Spearman rank correlations between calibration gain and three measures of calibration-to-test distance based on basic statistics, band power, and channel covariance. For all models, the absolute values of the median within-subject Spearman correlations across subjects were 0.15 or lower. These distance measures capture differences in the input EEG signal characteristics but do not directly reflect the task-related representations learned by the classification model. These findings indicate that the examined statistical distances between input EEG signals alone may not adequately explain the variation in calibration gain, suggesting the importance of investigating model-aware distance measures that account for the internal feature representations learned by the models.

In contrast, the label composition of the calibration set was associated with calibration gain in certain models. For the 12 participants with calculable correlations between label-related metrics under the 3-trial condition, we examined within-subject Spearman rank correlations between calibration gain and three metrics (calibration class count, label coverage, and the $L_1$ distance between label distributions). The median Spearman correlation coefficients across participants were +0.39, +0.39, and −0.39 for the GIN-LSTM model, and +0.61, +0.47, and −0.23 for the LSTM model. For MLP, 1D-CNN, and Simple GNN, the absolute values of the median within-subject Spearman correlations across subjects were 0.19 or lower for all three label-related measures. Because the study did not limit the number of classes in the calibration set, the partitions included a mix of sets with either one class or multiple classes (2–3), even under the 3-trial condition. Including multiple fear classes in the calibration set may reduce learning bias toward a single class by providing supervisory information for different classes. This may partly explain the associations between label composition and calibration gain observed for GIN-LSTM and LSTM. In contrast, MLP, 1D-CNN, and Simple GNN showed small median correlations with the label-related measures across subjects. These findings suggest that label diversity alone does not guarantee successful personalization; the extent to which its benefits can be exploited may also depend on the model's architectural inductive biases and its ability to adapt to limited data.

These exploratory findings indicate that calibration-set label composition showed stronger associations with calibration gain than the examined EEG feature-based distances for some models, suggesting that these relationships may depend on model architecture and adaptation characteristics. In EEG-based brain–computer interfaces, active learning approaches that integrate prediction uncertainty with representativeness have also been proposed [33]. Building on these findings, an important direction for future research is to develop a framework that leverages representativeness and prediction uncertainty in the latent feature space of a pretrained LOSO base model to actively select the most informative calibration trials from a limited pool. This model-aware data-selection strategy could enhance the stability of practical few-trial personalization.

## *E. Limitations*

Although this study has several limitations, it also offers important guidance for future research. The first limitation concerns the dataset and sample size. The analysis included only 144 trials from 28 participants for whom fear labels could be assigned, and only seven trials were labeled as No Fear. This small dataset and substantial class imbalance may have increased the uncertainty of the classification performance estimates. Similarly, the few-trial personalization analysis included only 16 participants who met the required criteria, whereas the correlation analysis of label-related metrics was limited to 12 participants. Furthermore, the four-level fear labels were not based on direct fear ratings. Instead, they were inferred from participants' self-assessments of valence, arousal, and dominance in the DEAP dataset, using a previously established definition [11]. Future research should therefore determine whether these findings are reproducible, either by using datasets with direct fear ratings or by evaluating the results across multiple datasets.

The second point concerns constraints on model training and personalization methods. To ensure fairness, comparisons among models were conducted while holding key hyperparameters constant. Consequently, these comparisons do not represent each architecture’s peak performance. We employed standard full fine-tuning, in which all trainable parameters and, where applicable, batch normalization running statistics were updated. Alternative conditions, such as classifier-only fine-tuning or keeping batch normalization statistics fixed, may yield different results—particularly for models such as MLPs with a large number of parameters. Conversely, applying a common full fine-tuning protocol highlighted an important model-dependent vulnerability: adaptation outcomes, including performance deterioration, differed substantially across architectures when only very limited calibration data were available. These differences may partly reflect varying susceptibility to overfitting. A promising avenue for future research is to investigate whether adaptation strategies that restrict parameter updates, such as layer freezing and parameter-efficient fine-tuning, can mitigate these vulnerabilities.

Third, there is scope to further refine the disentanglement of evaluation factors and improve the metrics used in correlation analyses. The individual contributions of 50% window overlap, repeated baseline subtraction, and shared trial-specific signal components to the high performance under window-wise CV were not separately quantified in this study. Nevertheless, the substantial performance gap observed in this study highlights the risk that random window-wise splitting may substantially overestimate generalization performance on unseen trials when windows from the same trial appear in both the training and test sets. Moreover, in few-trial personalization, changing the data partition also changes the test set, which contains at least two trials. Consequently, the effect of calibration-trial selection cannot be isolated from that of changes in test-set composition. In addition, the six calibration metrics examined capture fundamental properties of the input space and label configuration. Their relationship to a trained model’s latent representations or decision boundaries remains an area for future investigation. Furthermore, label coverage and label-distribution $L_1$ distance are post hoc measures that require ground-truth test labels. Although these measures cannot be used directly as a priori selection criteria in real-world deployment, these exploratory results provide empirical evidence that calibration-set label diversity may be an important factor associated with adaptation effectiveness in certain models. Building on this insight, future research should develop a priori selection metrics that are based on the latent feature space and do not rely on test labels.

Fourth, the DEAP dataset provides one set of post-stimulus self-assessments for each trial after a 60-s stimulus-viewing period. As a result, the 19 extracted 6-s windows may not reflect a fear state of uniform intensity. To address this temporal label ambiguity, a promising direction for future work is to incorporate trial-level weakly supervised learning methods, such as EmotionMIL [34], which uses multiple-instance learning, into the evaluation framework proposed in this study.

Despite these limitations, this study highlights the risk of same-trial information leakage, the strong model dependence of few-trial adaptation, substantial variability across calibration/test partitions, and model-dependent associations between label composition and calibration gain. Collectively, these findings provide a foundation for the rigorous evaluation and personalization of future EEG-based fear classification systems.

## V. CONCLUSION

In this study, we systematically investigated evaluation protocols and few-trial personalization across five deep learning architectures for EEG-based four-level fear classification, yielding four principal contributions. First, the comparison of evaluation protocols showed substantially lower Macro-F1 scores under trial-wise CV than under window-wise CV for all five models. LOSO CV also yielded low classification performance, highlighting the challenges of generalization to unseen trials and subjects. Second, using a controlled protocol with matched test sets, we compared the performance changes associated with using one to three calibration trials. We observed positive mean calibration gains for all three calibration sizes for 1D-CNN and GIN-LSTM, whereas MLP showed negative mean gains relative to its corresponding no-fine-tuning baseline. Third, beyond average metrics, we quantified substantial variability in calibration gains across model architectures, target subjects, and data partitions. Fourth, the examined EEG feature-based distances showed small median within-subject correlations with calibration gain, whereas label-composition measures showed larger correlations in some models.

Overall, these findings highlight the importance of evaluating few-trial personalization in terms of both its mean performance gains and its variability across subjects and calibration/test partitions. Nevertheless, this study has several limitations, including reliance on a single imbalanced dataset (DEAP), a limited number of target subjects for personalization, exclusive use of full fine-tuning, and variations in test sets across calibration/test partitions. Future work will address these limitations by validating our findings on additional datasets, investigating parameter-efficient update methods suited to small sample sizes, and developing calibration-trial selection strategies based on the internal representations and prediction uncertainty of pretrained LOSO models to improve both the effectiveness and stability of personalization.

## ACKNOWLEDGMENT

The authors acknowledge the use of AI-based tools, including ChatGPT and Grammarly, for assistance with code development, manuscript drafting, and language editing throughout the manuscript preparation process. All code and content were reviewed, verified, and finalized by the authors, who take full responsibility for the entire manuscript.